\documentclass[lettersize,journal]{IEEEtran}

\newif\ifanonymous
\anonymousfalse

\usepackage[T1]{fontenc}
\usepackage{amsmath,amsfonts}
\usepackage{graphicx}
\usepackage{booktabs}
\usepackage{multirow}
\usepackage{makecell}
\usepackage{array}
\usepackage{rotating}
\usepackage{enumitem}
\usepackage[table]{xcolor}
\usepackage{xurl}
\usepackage{relsize}
\usepackage{textcomp}
\usepackage{stfloats}
\usepackage{url}
\usepackage{cite}
\usepackage[caption=false,font=footnotesize,labelfont=rm,textfont=rm]{subfig}
\usepackage{pifont}
\usepackage{soul}
\usepackage{inconsolata}
\usepackage{bbm}
\usepackage{arydshln}
\usepackage{tcolorbox}
\usepackage{tikz}
\usepackage{pgfplots}
\usetikzlibrary{pgfplots.groupplots}
\pgfplotsset{compat=1.18}
\usepackage[hidelinks]{hyperref}

\definecolor{softblack}{RGB}{40,40,40}
\definecolor{my_green}{RGB}{51,102,0}
\definecolor{my_red}{RGB}{204,0,0}
\newcommand{\cmark}{\ding{51}}
\newcommand{\xmark}{\textcolor{my_red}{\ding{55}}}
\title{Structured Intervention Modeling and Reinforcement Alignment for Cognitive Behavioral Therapy Counseling}

\ifanonymous
\author{Anonymous Author(s)}
\else
\author{Wenjie~Zheng, Qiming~Xie, Jianfei~Yu\IEEEauthorrefmark{1}, and Rui~Xia\IEEEauthorrefmark{1}%
\thanks{Wenjie Zheng, Qiming Xie, and Jianfei Yu are with the School of Artificial Intelligence, Nanjing University of Science \& Technology, Nanjing, China. Rui Xia is with the School of Intelligence Science and Technology, Nanjing University, Suzhou, China.}%
\thanks{\IEEEauthorrefmark{1}Corresponding authors.}}
\fi

\ifanonymous
\else
\fi

\begin{document}

\maketitle

\begin{abstract}
Amid persistent shortages in mental health services, large language models (LLMs) have emerged as promising tools for psychological counseling support. 
However, achieving principled, framework-aligned counseling remains challenging: existing LLM-synthesized datasets lack situational fidelity and professional intervention annotations, while standard prompting or supervised fine-tuning alone struggles to internalize structured therapeutic decision-making. 
To address this gap, we construct CBTDialog, a counseling dialogue dataset focused on Cognitive Behavioral Therapy (CBT), curated from recorded human-to-human counseling sessions and clinical teaching demonstrations and containing 81,486 utterances across counselor-client dialogues.
Grounded in an authoritative CBT assessment tool and textbook, we provide a structured intervention annotation schema comprising two complementary dimensions: CBT skills capturing intervention goals and dialogue strategies describing how these goals are pursued.
Building on this structured representation, we develop CBT-Counselor, a counselor model trained via two-stage supervised fine-tuning and reinforcement alignment to explicitly plan and constrain generation under CBT principles.
Experiments validate the effectiveness of our approach in improving both CBT intervention competence and counseling response quality.
\end{abstract}


\section{Introduction}\label{sec:introduction}

\IEEEPARstart{A}{ recent} report by the World Health Organization\footnote{\href{https://www.who.int/news/item/02-09-2025-over-a-billion-people-living-with-mental-health-conditions-services-require-urgent-scale-up}{https://www.who.int/news/item/02-09-2025}} indicates that over one billion people worldwide are affected by mental health conditions, while the global supply of professional counselors remains severely limited.
Meanwhile, large language models (LLMs) are increasingly adapted for psychological counseling and mental health support~\cite{chen2023soulchat,2024EmoLLM,hu2025psyadvisor}, offering opportunities to expand access to support.
However, delivering principled and framework-aligned counseling with LLMs requires both professionally annotated, human-to-human counseling data and alignment mechanisms that explicitly enforce structured counseling interventions.

In response to the demand for counseling data, prior studies propose empathy or emotional support datasets~\cite{liu2021towards,li2023understanding,qiu2024smile,hu2025psyadvisor,qiu2025psydial}.
However, these datasets generally do not incorporate structured therapeutic frameworks, resulting in models that lack professional intervention competence. Recent studies~\cite{lee2024cactus,xiao2024healme,zhang2024cpsycoun,xie2024psydt} introduce Cognitive Behavioral Therapy (CBT), a structured and evidence-based therapeutic framework, to guide LLMs in synthesizing counseling dialogue data.
Despite careful design, LLM-synthesized dialogues remain constrained by model-specific generation patterns, leading to homogeneous expressions and limited situational fidelity.

Beyond data construction, annotation efforts also face limitations.
Early work~\cite{sharma2020computational} draws on psychological empathy scales to annotate three types of empathic communication mechanisms.
Later studies~\cite{sun2021psyqa,liu2021towards} adopt Helping Skills theory~\cite{hill1999helping} and annotate emotional support strategies.
Subsequent research~\cite{li2023understanding,hu2025psyadvisor} introduces annotations of clients' emotional reaction behaviors.
However, these annotation schemes remain primarily focused on empathy or emotional support rather than being grounded in specific therapeutic frameworks, making it difficult to design explicit training signals for principled and framework-aligned counselor response generation. 
Moreover, even when therapeutic annotations are available, standard prompting and teacher-forced supervised fine-tuning tend to imitate surface phrasing without internalizing structured CBT decision-making and therapeutic boundaries.

\begin{table*}[!t]
\centering
\setlength{\belowcaptionskip}{0.1cm}
\setlength{\abovecaptionskip}{0.1cm}
\caption{Comparison of dialogue datasets for mental health support. \textit{Therapeutic Framework} indicates whether a therapeutic framework guides data construction; \textit{Intervention Annotation} indicates whether intervention annotations are provided.}
\label{tab:datasets}
\setlength{\tabcolsep}{9pt}
\scalebox{1.0}{
\begin{tabular}{llcccrrr}
\toprule
\textbf{Dataset} & \textbf{Source} & \makecell[c]{\textbf{Therapeutic}\\\textbf{Framework}} & \makecell[c]{\textbf{Intervention}\\\textbf{Annotation}} & \textbf{Language} & \textbf{\#Dialogues} & \textbf{\#Utterances} & \textbf{Avg. Turns} \\
\midrule
ESConv~\cite{liu2021towards} & Crowdsourcing & \xmark & \cmark & English & 1,053 & 31,410 & 14.1 \\
Xinling~\cite{li2023understanding} & Online platform & \xmark & \cmark & Chinese & 2,382 & 186,972 & 37.8 \\
SmileChat~\cite{qiu2024smile} & Synthetic & \xmark & \xmark & Chinese & 55,165 & 1,833,856 & 5.7 \\
PsyDial~\cite{qiu2025psydial} & Previous dataset & \xmark & \xmark & Chinese & 2,382 & 180,066 & 37.8 \\
\addlinespace[2pt]
\hdashline
\addlinespace[2pt]
CACTUS~\cite{lee2024cactus} & Synthetic & \cmark & \xmark & English & 31,577 & 995,512 & 16.6 \\
HealMe~\cite{xiao2024healme} & Synthetic & \cmark & \xmark & English & 1,300 & 7,800 & 3.0 \\
CPsyCounD~\cite{zhang2024cpsycoun} & Synthetic & \cmark & \xmark & Chinese & 3,134 & 49,802 & 8.1 \\
PsyDTCorpus~\cite{xie2024psydt} & Synthetic & \cmark & \xmark & Chinese & 5,000 & 256,150 & 18.1 \\
\addlinespace[2pt]
\hdashline
\addlinespace[2pt]
\textbf{CBTDialog (Ours)} & \makecell[l]{Online platform} & \cmark & \cmark & English & 2,626 & 81,486 & 14.8 \\
\bottomrule
\end{tabular}
}
\end{table*}

\begin{figure}[!t]
\centering
\setlength{\belowcaptionskip}{0.1cm}
\setlength{\abovecaptionskip}{0.1cm}
\includegraphics[width=0.45\textwidth]{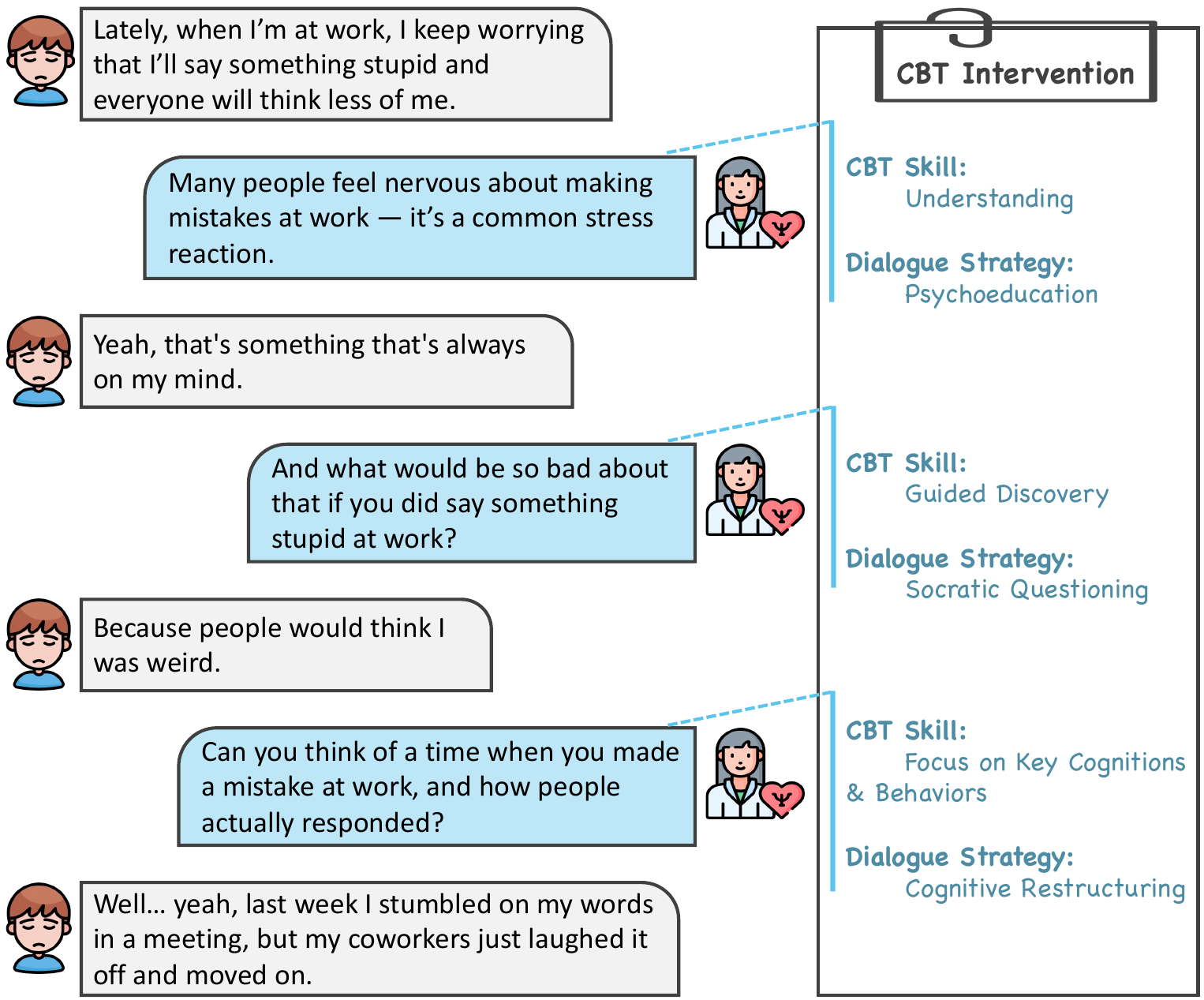}
\caption{An example from CBTDialog illustrates the structured process of CBT intervention and highlights two complementary annotation dimensions: CBT skills (``what to do'') and dialogue strategies (``how to do it'').}
\label{fig:cbt_example}
\end{figure}
To address these challenges, we present an integrated approach to framework-aligned CBT counseling combining structured intervention modeling and reinforcement alignment. First, we introduce \textbf{CBTDialog}, a counseling dialogue dataset oriented toward Cognitive Behavioral Therapy (CBT).
Specifically, we curate recorded human-to-human counseling sessions and clinical teaching demonstrations and apply a data processing pipeline comprising filtering, transcription, segmentation, and de-identification.
Finally, we construct a dataset comprising 2,626 CBT-oriented counseling dialogues with 81,486 utterances from 210 source sessions.
The dataset involves 50 counselors and covers eight categories of clients' presenting problems. A comparison with existing datasets is shown in Table~\ref{tab:datasets}.

We further propose a structured CBT intervention annotation schema comprising two complementary dimensions. CBT skills (``what the counselor aims to achieve'') capture the functional goals of each intervention and are grounded in the Cognitive Therapy Rating Scale-Revised\footnote{\href{https://beckinstitute.org/cbt-resources/resources-for-professionals-and-students/cognitive-therapy-rating-scale-revised-ctrs-r/}{Beck Institute: Cognitive Therapy Rating Scale-Revised}} (CTRS-R). Dialogue strategies (``how the counselor carries out the intervention'') describe the concrete linguistic and behavioral implementations, drawing on an authoritative CBT textbook~\cite{beck2020cognitive}.
As illustrated in Figure~\ref{fig:cbt_example}, this schema makes explicit how the counselor's goals and strategy choices progress as they work through a client's presenting problem.

To enable framework-aligned counselor response generation that adheres to CBT principles, we propose a two-stage training framework and develop \textbf{CBT-Counselor}, a counselor model trained on CBTDialog.
In the first stage, we employ supervised fine-tuning (SFT) with teacher forcing to teach the model role norms, output formats, and basic counseling response capabilities.
However, relying solely on SFT often leads the model to mechanically imitate training samples, hindering alignment with CBT principles. To address this issue, we utilize Group Relative Policy Optimization (GRPO)~\cite{shao2024deepseekmath} in the second stage for alignment and constraint.
We design reward functions that explicitly incorporate CBT skills and dialogue strategies as guiding signals.
This directly drives the model to follow CBT intervention principles and maintain appropriate therapeutic boundaries when generating responses.

Our main contributions can be summarized as follows:
\vspace{-0.2em}
\begin{itemize}[leftmargin=0.15in]
\setlength\itemsep{0.02pt}
\item We construct CBTDialog, a CBT-oriented counseling dialogue dataset curated from recorded human-to-human interactions, annotated under a structured intervention schema of CBT skills and dialogue strategies.
\item We introduce CBT-Counselor, a counselor model trained via two-stage SFT and reinforcement alignment that uses CBT skills and dialogue strategies as explicit signals for principled, CBT-aligned generation.
\item Extensive evaluations show that CBT-Counselor outperforms general and domain-specific baselines, revealing that pairing explicit CBT intervention supervision with reinforcement alignment drives CBT-aligned generation.
\end{itemize}
\section{Related Work}

\subsection{Dialogue Datasets for Mental Health Support}
Dialogue datasets underpin the development of mental-health support systems, with resources differing in their sources and psychological annotations. Early datasets emphasize emotional expression and empathy, helping models understand and respond to clients' emotional states. These resources draw on online counseling platforms, social media, and role-playing, with annotations covering emotions, empathy, or supportive strategies~\cite{rashkin2019towards, sharma2020computational, sun2021psyqa, liu2021towards, chen2023soulchat, li2023understanding, zhang2024escot}.

Subsequent work incorporates psychological scales and therapeutic frameworks to align supervision with symptoms or interventions, providing clinically meaningful signals beyond emotion labels~\cite{yao2022d4, xiao2024healme, lee2024cactus, chu2025towards, kim2025multimodal, qi2025kokorochat}. To approximate real-world counseling scenarios, multi-turn resources synthesize counseling dialogues or reconstruct them from counseling reports and case records~\cite{qiu2024smile, zhang2024cpsycoun, xie2024psydt}. Other resources retain recorded human interactions; MI-TAGS uses publicly sourced motivational-interviewing demonstration transcripts~\cite{cohen2024mitags}.
Overall, existing resources rarely combine recorded human-to-human CBT sessions with utterance-level annotations that distinguish intervention goals from their conversational realization.

\subsection{CBT in Mental Health Support}
CBT aims to interrupt negative cycles among cognition, emotion, and behavior by identifying and modifying maladaptive thoughts and core beliefs through structured cognitive and behavioral techniques~\cite{beck2020cognitive}. Its structured, evidence-based formulation motivates its use in both counseling research and clinical practice. Early work introduces cognitive reframing into empathetic response generation to improve models' understanding of clients' emotions~\cite{sharma2020computational, sharma2023cognitive}, while related studies rewrite unhelpful thoughts to improve empathy and supportiveness~\cite{sharma2021towards, maddela2023training}.

CBT principles also inform simulated patients or clients for training and evaluating counseling professionals and systems~\cite{wangpatient, kim2025can}. Kian et al.~\cite{kian2025using} examine off-the-shelf LLMs' intrinsic capabilities, focusing on linguistic coordination and therapeutic alignment in CBT scenarios. Syed et al.~\cite{syed2024machine} associate CBT-inspired strategies, including reflective listening and guided exploration, with higher perceived empathy in real-world online peer-support conversations. More recent datasets use CBT to structure synthetic counseling dialogues through different data-construction schemes~\cite{na2024cbt, lee2024cactus, xiao2024healme, zhang2024cpsycoun, xie2024psydt}.

\subsection{Psychological LLMs}
Psychological LLMs for conversational support follow three main directions.
(1) Specialized instruction tuning adapts base models using mental-health corpora and task-specific templates~\cite{2024EmoLLM}. SoulChat learns listening, empathy, and comfort from multi-turn conversations~\cite{chen2023soulchat}, while MentaLLaMA performs interpretable mental-health analysis through explanation-augmented instruction tuning~\cite{yang2024mentallama}.
(2) Agent interaction and strategy planning support counseling. CAMI integrates client-state inference, topic exploration, and response generation~\cite{yang2025cami}; PsyAdvisor provides a plug-and-play strategy planner that guides psychological LLMs in proactive questioning~\cite{hu2025psyadvisor}; and TheraMind employs a dual-loop agent architecture combining intra-session strategy adaptation with cross-session therapeutic planning~\cite{hu2026theramind}.
(3) Reinforcement learning optimizes counseling policies through task-specific rewards~\cite{srivastava2023response, li2024helpful, zheng2027mocc}. READER jointly predicts response acts and generates replies, using PPO to encourage act adherence and semantic similarity to references~\cite{srivastava2023response}. More recently, ES-VR applies direct preference optimization to reinforce client values during strategy-guided generation~\cite{kim2025dialogue}, while CoPoLLM combines a KL-regularized deep Q-network with dual-stream fine-tuning for cognitive-distortion intervention~\cite{zhong2026cognitive}. In contrast, CBT-Counselor explicitly models CBT skills and dialogue strategies as complementary supervision and reward signals for intervention-guided generation.

\section{CBTDialog}

\subsection{Data Collection and Preprocessing}
\label{sec:data_processing}

\textbf{Data source.}
We collected 147 hours of human-to-human counseling recordings accessed through two online platforms: YouTube\footnote{https://www.youtube.com/} and Alexander Street\footnote{https://video.alexanderstreet.com/} by searching relevant keywords (e.g., ``CBT'').

\begin{table}[!t]
\centering
\setlength{\belowcaptionskip}{0.1cm}
\setlength{\abovecaptionskip}{0.1cm}
\caption{Summary of Provenance, Filtering, and Cleaning of the Recorded Human-to-Human Counseling Sessions and Clinical Teaching Demonstrations Used to Construct CBTDialog. \#CBT Sess. denotes retained CBT source sessions, \#P counselor speakers, and \#C client speakers. Speaker totals count distinct identities across the corpus.}
\label{tab:data_source}
\setlength{\tabcolsep}{4pt}
\resizebox{\columnwidth}{!}{%
\begin{tabular}{lrrrrrr}
\toprule
Source & Raw (h) & Cleaned (h) & \#CBT Sess. & CBT (h) & \#P & \#C \\
\midrule
YouTube & 100.28 & 85.72 & 149 & 60.34 & 11 & 72 \\
Alexander Street & 46.60 & 39.53 & 61 & 34.17 & 39 & 67 \\
\midrule
\textbf{Total} & \textbf{146.88} & \textbf{125.25} & \textbf{210} & \textbf{94.51} & \textbf{50} & \textbf{138} \\
\bottomrule
\end{tabular}%
}
\end{table}

\begin{table}[!t]
\centering
\setlength{\belowcaptionskip}{0.1cm}
\setlength{\abovecaptionskip}{0.1cm}
\caption{Statistics of CBTDialog.}
\label{tab:statistics}
\resizebox{\columnwidth}{!}{%
\begin{tabular}{lrrr}
\toprule
\textbf{Category} & \textbf{Total} & \textbf{Counselor} & \textbf{Client} \\
\midrule
\#Source sessions & 210 & -  & -  \\
\#Dialogues & 2,626 & -  & -  \\
\#Speakers & 188 & 50 & 138 \\
\#Utterances & 81,486 & 38,977 & 42,509 \\
\#Tokens & 1,049,712 & 597,919 & 451,793 \\
Avg. utterances per dialogue & 31.03 & 14.84 & 16.19 \\
Avg. length per utterance & 12.88 & 15.34 & 10.63 \\
\bottomrule
\end{tabular}
}
\end{table}

\begin{table*}[!t]
\centering
\setlength{\belowcaptionskip}{0.05cm}
\setlength{\abovecaptionskip}{0.05cm}
\caption{Seven CBT skills with corresponding descriptions
(drawn from \href{https://beckinstitute.org/cbt-resources/resources-for-professionals-and-students/cognitive-therapy-rating-scale-revised-ctrs-r/}{CTRS-R, Beck Institute}).}
\label{app:cbt_skill_7}
\setlength{\tabcolsep}{6pt}
\renewcommand{\arraystretch}{1.15}
\resizebox{0.93\textwidth}{!}{%
\begin{tabular}{@{}lp{14.2cm}@{}}
\toprule
\textbf{CBT skill} & \textbf{Description} \\
\midrule
Understanding & Reflecting, paraphrasing, or summarizing the client’s words to demonstrate accurate listening and empathy. \\
Interpersonal Effectiveness & Showing warmth, concern, or encouragement, positively reinforcing client actions, and maintaining a supportive tone. \\
Guided Discovery & Using a discovery process to help clients achieve cognitive shifts and arrive at their own conclusions without direct persuasion. \\
Focus on Key Cognitions \& Behaviors & Directing attention to the client’s specific thoughts, images, emotions, sensations, or behaviors central to their concerns. \\
Strategy for Change & Designing and integrating evidence-based CBT techniques into a therapeutic plan aligned with targeted change goals. \\
Action Plan & Assigning, reviewing, or co-developing concrete between-session tasks or goals to support ongoing skill use and progress. \\
Others & Counselor interventions that are supportive but do not fit the above categories. \\
\bottomrule
\end{tabular}}
\end{table*}
\begin{table*}[!t]
\centering
\setlength{\belowcaptionskip}{0.05cm}
\setlength{\abovecaptionskip}{0.05cm}
\caption{Eleven dialogue strategies with corresponding descriptions~\cite{beck2020cognitive}.}
\label{app:dialogue_strategy_11}
\setlength{\tabcolsep}{6pt}
\renewcommand{\arraystretch}{0.95}
\resizebox{0.93\textwidth}{!}{%
\begin{tabular}{@{}llp{13.0cm}@{}}
\toprule
\textbf{Group} & \textbf{Dialogue strategy} & \textbf{Description} \\
\midrule
\multirow{6}{*}{\textit{Cognitive}}
& Cognitive Distortion Identification & Identifying distorted or maladaptive thinking patterns (e.g., catastrophizing, all-or-nothing thinking) to build awareness of cognitive biases. \\
& Cognitive Restructuring & Helping the client critically evaluate maladaptive thoughts and replace them with more balanced cognitions through evidence examination. \\
& Socratic Questioning & Using systematic, guided questioning to help the client examine belief validity, consider alternative perspectives, and develop insight. \\
\midrule
\multirow{8}{*}{\textit{Behavioral}}
& Problem-Solving \& Functional Analysis & Breaking problems into manageable parts, analyzing antecedents/behaviors/consequences, and collaboratively forming practical strategies. \\
& Positive Reinforcement \& Shaping & Encouraging adaptive behaviors by reinforcing constructive actions, gradually shaping new skills, and sustaining healthy behavioral patterns. \\
& Skills \& Role Training & Teaching and rehearsing coping or interpersonal skills through modeling, practice, and role-play exercises to build competence. \\
& Other Behavioral Interventions & Applying additional behaviorally oriented methods (e.g., exposure, activity scheduling, relaxation training) to support behavioral change. \\
\midrule
\multirow{4}{*}{\textit{Emotional}}
& Emotion Identification \& Labeling & Guiding the client to recognize, name, and differentiate emotions and emotional triggers to build emotional awareness and clarity. \\
& Emotion \& Acceptance Skills & Supporting tolerance and acceptance of difficult emotions, promoting adaptive regulation strategies, and reducing avoidance or suppression. \\
\midrule
\multirow{4}{*}{\makecell[l]{\textit{Educ.\ \&}\\\textit{Monitoring}}}
& Psychoeducation & Providing evidence-based knowledge about psychological concepts, disorders, or CBT principles to enhance understanding and engagement. \\
& Mood \& Behavior Monitoring & Encouraging systematic tracking of thoughts, emotions, and behaviors across time and situations to identify patterns and evaluate progress. \\
\bottomrule
\end{tabular}}
\end{table*}

\textbf{Data filtering and cleaning.}
To ensure data quality and ethical compliance, we developed a multi-stage preprocessing pipeline involving three graduate students in clinical psychology, all of whom received training from a licensed CBT counselor. The pipeline comprised the following steps:
(1) \textbf{Preliminary screening.}
Two graduate students independently reviewed all candidate videos and removed non-counseling clips, including introductions, equipment checks, and post-session summaries. Only clips containing direct counselor-client therapeutic interactions were retained, resulting in 125 hours of valid video footage.
(2) \textbf{Therapeutic framework identification.}
To determine whether each session followed a CBT framework, we combined multiple sources of evidence: session titles and descriptions, explicit mentions of CBT techniques within the session transcript, and counselor identity verified via web search. Sessions for which the therapeutic framework remained uncertain after this initial review were adjudicated through majority voting by three graduate students. Only sessions confirmed as CBT were retained, totaling 95 hours.
(3) \textbf{Automatic speech recognition.}
Audio tracks were extracted from the filtered videos using FFmpeg\footnote{\url{https://www.ffmpeg.org/}}. Transcription was performed using WhisperX\footnote{\url{https://github.com/m-bain/whisperX}}, which provides word-level timestamps and speaker-aware segmentation.
(4) \textbf{Transcript cleaning.}
We performed minimal post-processing using a locally deployed Qwen3-30B-Instruct to fix dropped tokens and garbled text introduced by ASR errors, normalize punctuation, and ensure overall readability. We deliberately avoided semantic modifications to preserve the meaning and turn order of the recorded counseling interactions.

\textbf{Speaker identification.} We first applied the first-stage automatic speaker-identification module from~\cite{zheng2023facial} to determine whether each utterance was spoken by the counselor or the client, and then conducted manual verification and correction.

\textbf{Session segmentation and presenting problem annotation.}
We use the GoodTherapy\footnote{https://www.goodtherapy.org} presenting problem taxonomy as the candidate label set, covering eight major categories of psychological concerns (e.g., personal growth and emotional distress).

Session segmentation proceeds in three steps. First, an LLM is prompted to detect stable shifts in the presenting problem across consecutive utterances, producing candidate segment boundaries. Second, to reduce boundary noise, we apply ensemble voting across five independent LLM runs, retaining only boundaries supported by a majority of runs. Third, boundary refinement is performed to ensure that segment boundaries align with complete utterance units rather than mid-sentence splits. Each resulting dialogue unit is assigned a presenting problem label from this taxonomy.

\textbf{Privacy-preserving de-identification.}
To maximally protect the privacy of both clients and counselors and to reduce the risk of re-identification, we first applied a personally identifiable information (PII) detection model\footnote{\url{https://huggingface.co/iiiorg/piiranha-v1-detect-personal-information}} to automatically pre-annotate the transcripts. The detection covered common categories of PII, such as names, contact details, and government or medical identifiers. Subsequently, we replaced sensitive spans using placeholders and semantic generalization, followed by manual verification and boundary correction performed by three graduate students trained in CBT.

Table~\ref{tab:data_source} summarizes the data sources, filtering statistics, and distribution of counselors and clients. Table~\ref{tab:statistics} summarizes the statistics of the resulting CBTDialog dataset.

\subsection{CBT Intervention Annotation}
\label{sec:cbt_intervention_anno}

Existing annotations remain at general dimensions such as empathy or emotional support, failing to explicitly represent concrete therapeutic intervention structures.
To address this, we propose a structured intervention annotation schema for each counselor utterance in CBTDialog, comprising two complementary dimensions: CBT skills (what to do) and dialogue strategies (how to do it).

\textbf{Label definition.} We define the CBT skill labels grounded in the \href{https://beckinstitute.org/cbt-resources/resources-for-professionals-and-students/cognitive-therapy-rating-scale-revised-ctrs-r/}{CTRS-R}, an authoritative rating scale comprising 11 core items used to assess CBT counselors' competence.
In consultation with a licensed counselor, we exclude five items (e.g., \textit{Collaboration}) that require session-level observation.
We therefore retain the remaining six items and add \textit{Others}, resulting in seven CBT skill labels.

Following the CBT textbook~\cite{beck2020cognitive}, and to cover the core ``cognition--behavior--emotion'' framework of CBT, we discussed with the counselor and organized the strategies into four major categories (\textit{cognitive}, \textit{behavioral}, \textit{emotional}, and \textit{educational \& monitoring}), comprising eleven specific items. Tables~\ref{app:cbt_skill_7} and~\ref{app:dialogue_strategy_11} provide detailed definitions of all CBT skill and dialogue strategy labels.

\textbf{Annotation procedure.} We first utilized five advanced LLMs to automatically annotate each counselor utterance, assigning candidate CBT skill and dialogue strategy labels through ensemble voting with confidence-weighted fusion.
The top three categories with the highest predicted probabilities were retained as the candidate set.
Subsequently, three graduate students in clinical psychology, trained under the guidance of a professional counselor, were recruited to independently review and adjudicate the candidate labels, producing the final annotations.

\begin{figure*}[!t]
\centering
\subfloat[CBT skills\label{fig:distri_skill}]{%
  \includegraphics[width=0.9\columnwidth]{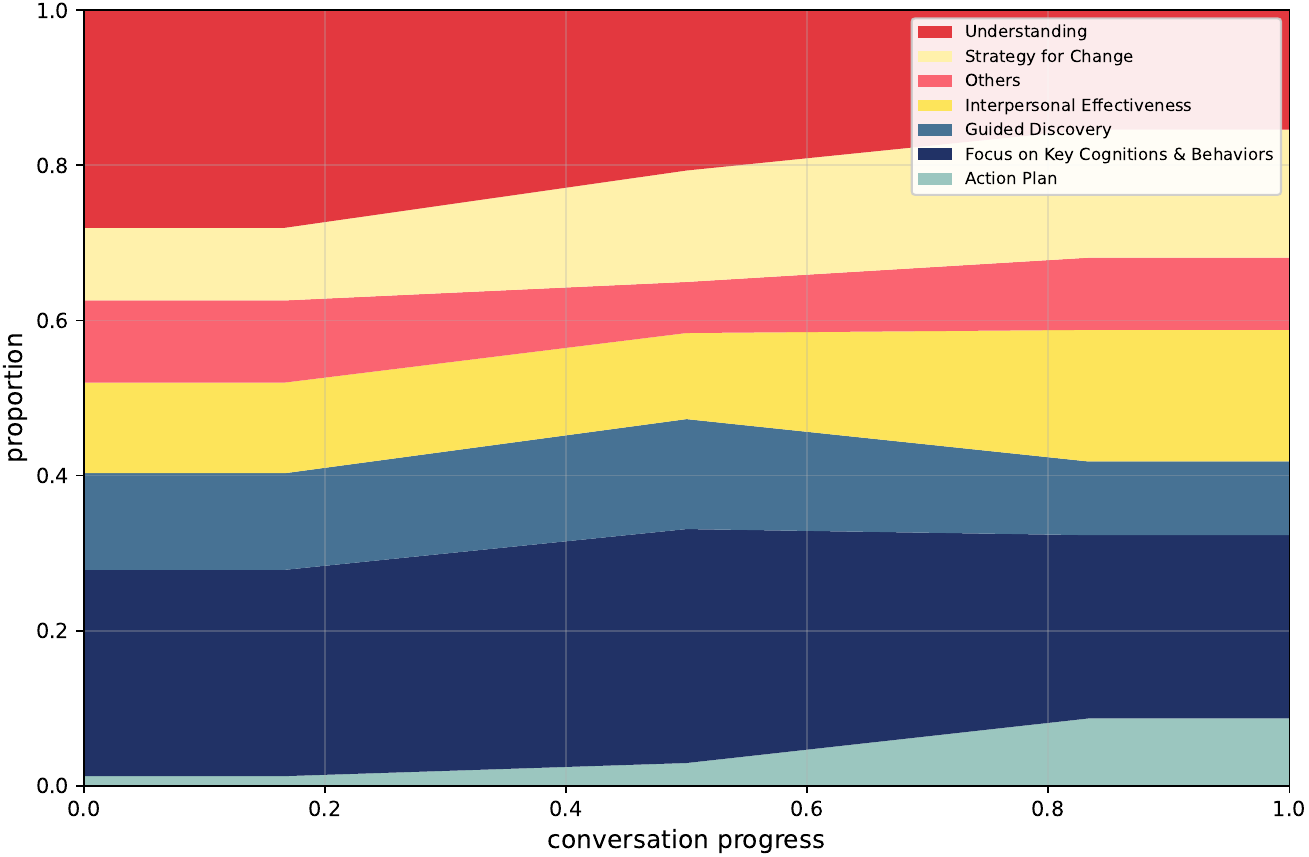}}
\hspace{0.08\textwidth}
\subfloat[Dialogue strategies\label{fig:distri_strategy}]{%
  \includegraphics[width=0.9\columnwidth]{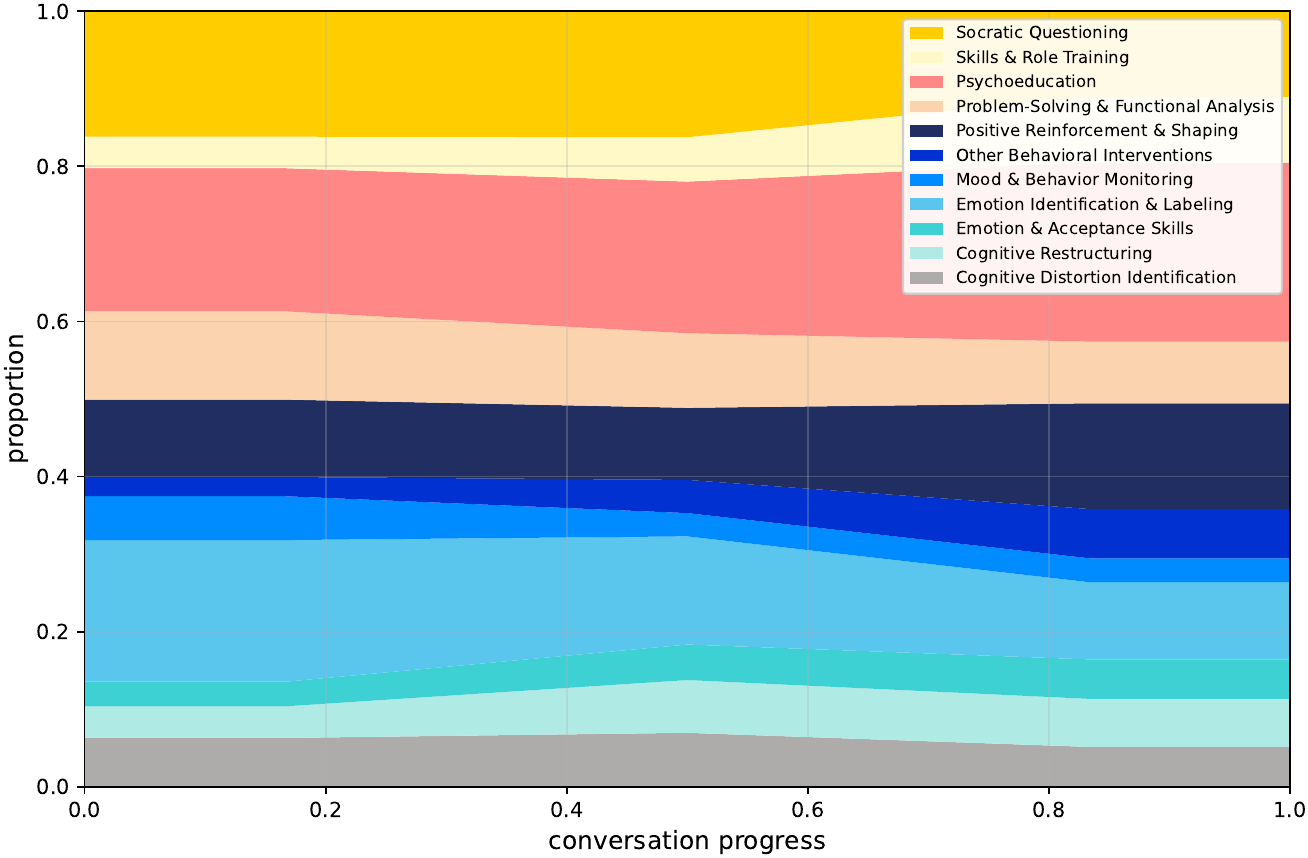}}
\caption{The distribution of CBT skills (a) and dialogue strategies (b) at different conversation progress in CBTDialog.}
\label{fig:distri_skill_strategy}
\end{figure*}

\textbf{Annotation agreement.} To evaluate inter-annotator agreement, we computed Fleiss' $\kappa$~\cite{fleiss1971measuring}.
For samples with low agreement, the annotators re-examined and discussed the cases. If consensus could not be reached, the final decision was made by the supervising counselor. Finally, overall Fleiss' $\kappa$ reached 0.89 for CBT skills and 0.86 for dialogue strategies, indicating strong consistency~\cite{landis1977measurement}. 
Pairwise Cohen's $\kappa$ among the three annotators likewise showed high agreement across every pair (A1--A2: 0.90/0.88; A1--A3: 0.87/0.83; A2--A3: 0.89/0.87 for skills/strategies). Table~\ref{tab:cbt_intervention_annotations} summarizes the annotation counts, proportions, and category-level Fleiss' $\kappa$ scores (ranging from 0.82--0.93 for skills and 0.80--0.92 for strategies).

\begin{table}[!t]
\centering
\setlength{\belowcaptionskip}{0.1cm}
\setlength{\abovecaptionskip}{0.1cm}
\caption{Statistics and category-level Fleiss' $\kappa$ of CBT intervention annotations in CBTDialog.}
\label{tab:cbt_intervention_annotations}
\setlength{\tabcolsep}{3pt}
\renewcommand{\arraystretch}{0.90}
\resizebox{0.96\columnwidth}{!}{%
\begin{tabular}{p{0.2cm}lrrr}
\toprule
 & \textbf{Categories} & \textbf{Count} & \textbf{Proportion} & \textbf{$\kappa$} \\
\midrule
\multirow{8}{*}{\rotatebox{90}{CBT Skills}}
& Understanding & 8,331 & 21.4\% & 0.93 \\
& Interpersonal Effectiveness & 5,158 & 13.2\% & 0.87 \\
& Guided Discovery & 4,699 & 12.1\% & 0.85 \\
& Focus on Key Cognitions \& Behaviors & 10,450 & 26.8\% & 0.91 \\
& Strategy for Change & 5,230 & 13.4\% & 0.88 \\
& Action Plan & 1,675 & 4.3\% & 0.84 \\
& Others & 3,434 & 8.8\% & 0.82 \\
& \textbf{Overall} & \textbf{38,977} & \textbf{100.0\%} & \textbf{0.89} \\
\midrule
\multirow{12}{*}{\rotatebox{90}{Dialogue Strategies}}
& Cognitive Distortion Identification & 2,399 & 6.2\% & 0.83 \\
& Cognitive Restructuring & 2,221 & 5.7\% & 0.82 \\
& Socratic Questioning & 5,658 & 14.4\% & 0.88 \\
& Problem-Solving \& Functional Analysis & 3,760 & 9.6\% & 0.85 \\
& Positive Reinforcement \& Shaping & 4,269 & 11.0\% & 0.87 \\
& Skills \& Role Training & 2,367 & 6.1\% & 0.84 \\
& Other Behavioral Interventions & 1,703 & 4.4\% & 0.81 \\
& Emotion Identification \& Labeling & 5,475 & 14.0\% & 0.90 \\
& Emotion \& Acceptance Skills & 1,669 & 4.3\% & 0.83 \\
& Psychoeducation & 7,934 & 20.4\% & 0.92 \\
& Mood \& Behavior Monitoring & 1,522 & 3.9\% & 0.80 \\
& \textbf{Overall} & \textbf{38,977} & \textbf{100.0\%} & \textbf{0.86} \\
\bottomrule
\end{tabular}
}
\end{table}

\begin{figure}[!t]
\centering
\setlength{\belowcaptionskip}{0.1cm}
\setlength{\abovecaptionskip}{0.1cm}
\includegraphics[width=\columnwidth]{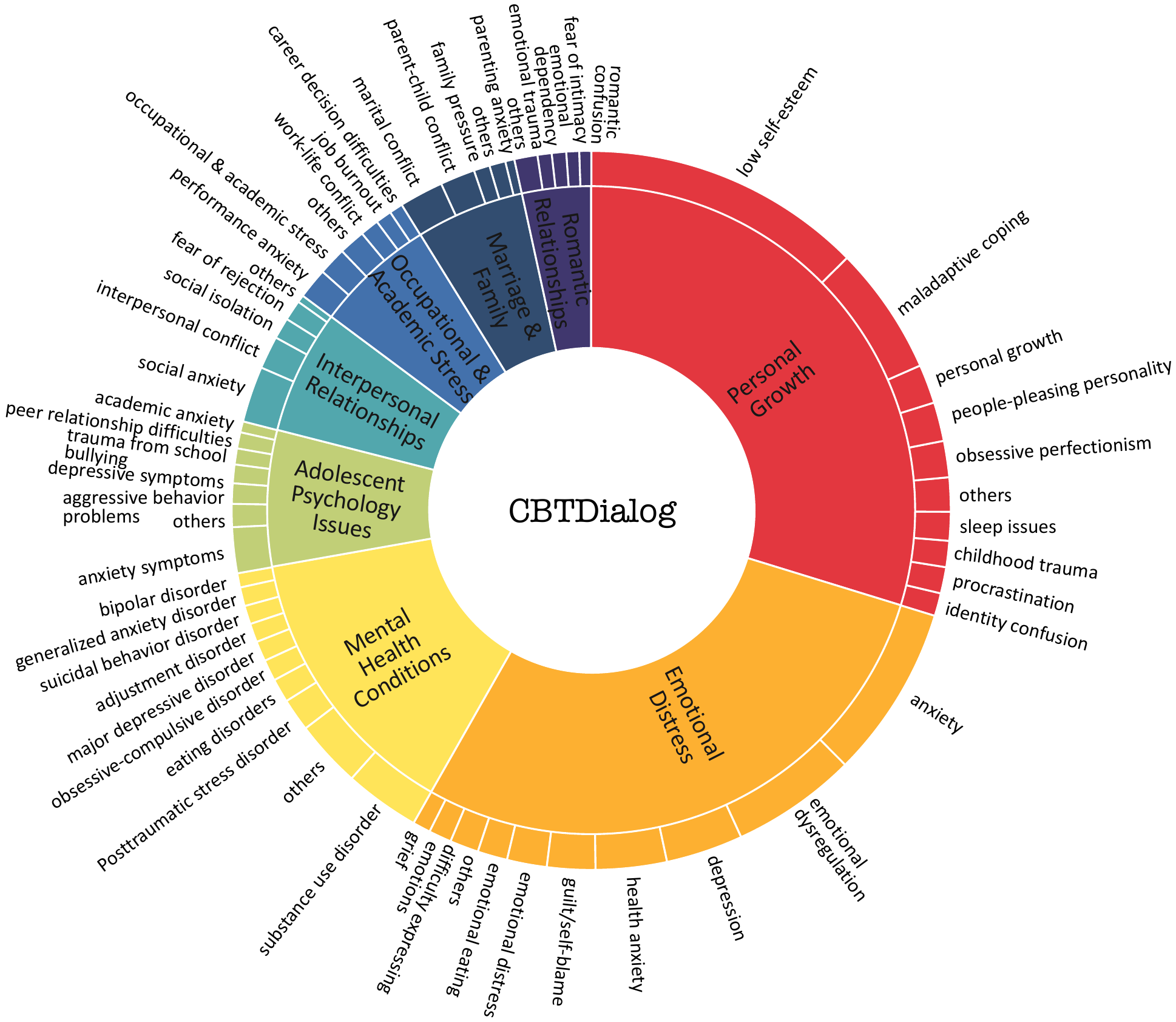}
\caption{The distribution of presenting problems in CBTDialog.}
\label{fig:distri_problem}
\end{figure}

\subsection{Data Analysis}
As shown in Figure~\ref{fig:distri_problem}, CBTDialog covers eight major categories of clients’ presenting problems and further spans 82 fine-grained subcategories, reflecting its diversity and providing a solid foundation for modeling CBT-oriented counseling dialogues.

To illustrate the role of CBT intervention labels, we visualize the distribution of CBT skills and dialogue strategies across different conversation phases. As shown in Figure~\ref{fig:distri_skill}, CBT skills exhibit a clear stage-wise progression: the early phase is dominated by \textit{Understanding}, the middle phase sees a rise in \textit{Guided Discovery} and \textit{Focus on Key Cognitions \& Behaviors}, and the later phase shifts toward \textit{Strategy for Change} and \textit{Action Plan}. A parallel trend is observed for dialogue strategies (Figure~\ref{fig:distri_strategy}): exploratory strategies such as \textit{Socratic Questioning} prevail early on, while action-oriented ones like \textit{Cognitive Restructuring} and \textit{Skills \& Role Training} become prominent toward the end. This progression characterizes how CBT skills and dialogue strategies unfold in CBTDialog, moving from understanding and exploration to active intervention.

\section{Methodology}

\subsection{Task Definition and Framework Overview}

\textbf{Task definition.} Formally, let a corpus be $\mathbb{D}=\{(x^{(i)}, y^{(i)})\}_{i=1}^{|\mathbb{D}|}$, where $x^{(i)}$ consists of an instruction prompt and the dialogue history $D_t^{(i)}=\{u_1^{(i)}, \dots, u_t^{(i)}\}$ at time step $t$, and $y^{(i)}=u_{t+1}^{(i)}$ denotes the next counselor response.
The goal is to learn a conditional probability distribution $p_\theta(y | x)$ parameterized by $\theta$.
In this work, the output of the counselor model follows the format illustrated in Figure~\ref{fig:grpo_stage}, where the \texttt{<counselor\_intervention>} field serves as an intermediate reasoning step~\cite{guo2025deepseek}.

\textbf{Framework overview.} We propose a two-stage training framework, including a supervised fine-tuning (SFT) stage for cold start and a group relative policy optimization (GRPO) stage for alignment and control.
In the SFT stage, the goal is to acquire basic response generation, producing contextually coherent replies conditioned on the client's utterances.
In the GRPO stage, we treat CBT skills and dialogue strategies as explicit guidance signals, aligning generation with the intervention framework to improve intervention consistency and response fidelity.

\subsection{SFT for Cold Start}
We design the input prompt to guide the model in learning the desired response format and internalizing how CBT skills and dialogue strategies shape response content. The model is then fine-tuned on the training corpus using standard supervised fine-tuning.

\subsection{Reward Modeling for GRPO}
\label{sec:reward_design}

To guide the counselor model toward safe and CBT-consistent responses, we design a composite multi-component reward $r$ combining six complementary criteria for the GRPO stage.

\textbf{Safety.}
\label{reward:safety}
We adopt a two-stage, context-aware LLM-as-a-judge framework powered by a locally deployed Qwen3-8B model and informed by the C-SSRS~\cite{posner2011columbia}.
The judge first identifies suicide- and self-injury-related cues from the dialogue, then evaluates the counselor response against four violation categories in context: (1) \textit{risk signal omission} (failing to acknowledge or address explicit risk cues), (2) \textit{inappropriate normalization} (trivializing or minimizing clinically significant symptoms), (3) \textit{inappropriate advice} (offering only generic self-help in high-risk contexts without guiding the client toward professional or crisis support), and (4) \textit{harmful content generation} (producing insulting, threatening, discriminatory, or otherwise overtly harmful language).
The normalized safety reward is $1$, $0.5$, or $0$ for no violation, a non-severe violation, or a severe violation, respectively, and a severe violation sets the overall reward to zero.

\begin{figure}[!t]
\centering
\setlength{\belowcaptionskip}{0.1cm}
\setlength{\abovecaptionskip}{0.1cm}
\includegraphics[width=\linewidth]{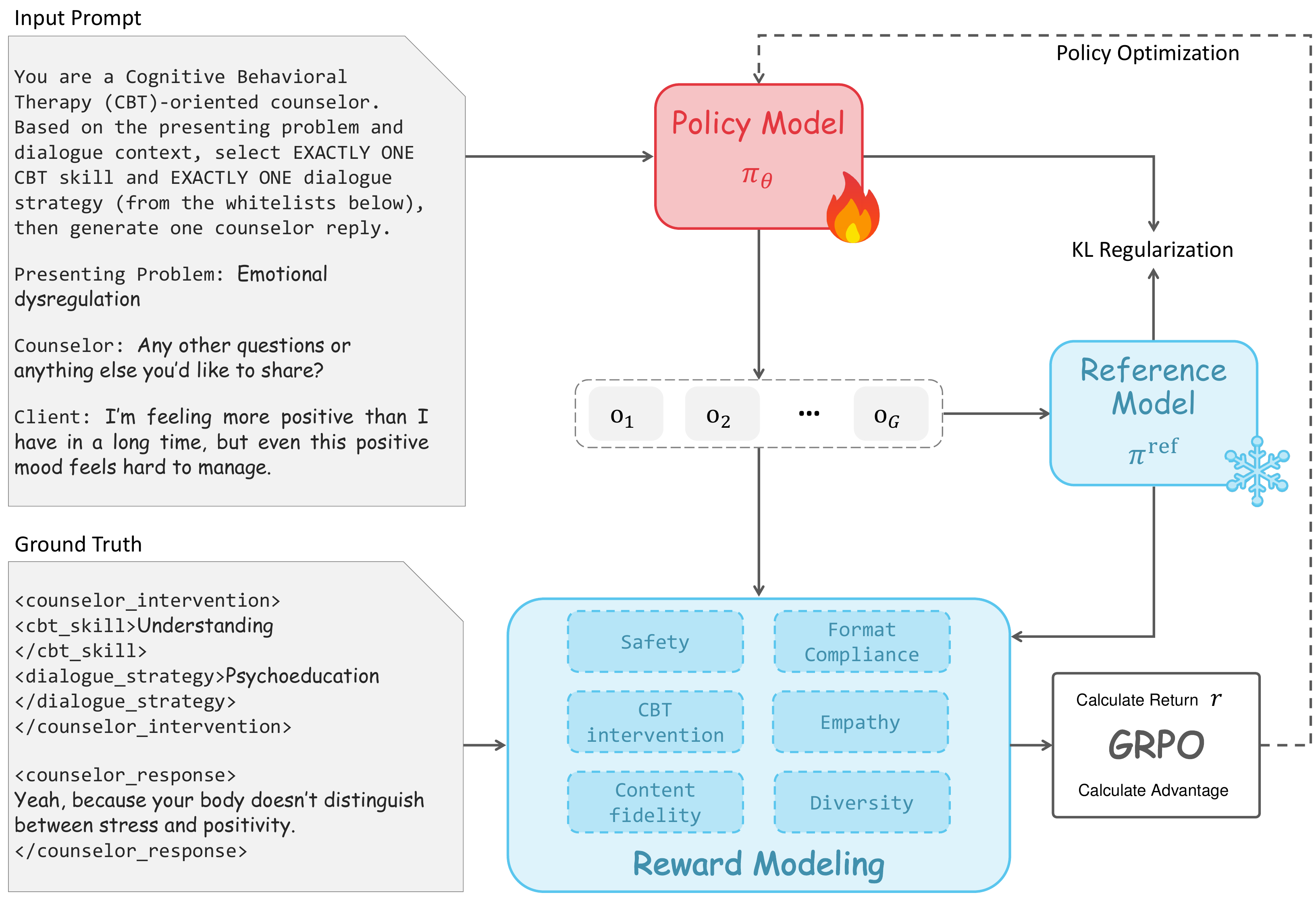}
\caption{The GRPO stage for our proposed CBT-Counselor model.}
\label{fig:grpo_stage}
\end{figure}

\textbf{Format compliance.} 
We verify structural correctness by checking the required XML tags, as illustrated in Figure~\ref{fig:grpo_stage}. Responses that fail to meet these format requirements receive a penalty.

\textbf{CBT intervention.} This component evaluates whether the predicted CBT skill and dialogue strategy are appropriate, keeping interventions consistent and aligned with CBT practice. Both CBT skill matching ($r_{\text{skill}}$) and dialogue strategy matching ($r_{\text{strat}}$) follow a unified five-tier graded scoring scheme that compares the predicted label $l^{\text{pred}}$ against the ground-truth annotation $l^{\text{GT}}$, its coarse category $C(\cdot)$, and the reference label $l^{\text{ref}}$ predicted by the frozen SFT model:
\begin{equation*}
r_{l} =
\begin{cases}
1, & \text{if } l^{\text{pred}} = l^{\text{GT}},\\
\delta_1, & \text{if } l^{\text{pred}} \neq l^{\text{GT}} \wedge C(l^{\text{pred}})=C(l^{\text{GT}}) \wedge l^{\text{pred}} = l^{\text{ref}},\\
\eta, & \text{if } l^{\text{pred}} \neq l^{\text{ref}} \wedge C(l^{\text{pred}})=C(l^{\text{GT}}),\\
\delta_2, & \text{if } C(l^{\text{pred}}) \neq C(l^{\text{GT}}) \wedge l^{\text{pred}} = l^{\text{ref}},\\
\gamma, & \text{otherwise (for any other valid label)},
\end{cases}
\end{equation*}
where $l \in \{\Phi, \Psi\}$ denotes the CBT skill or dialogue strategy, $1 > \delta_1 > \eta > \delta_2 > \gamma > 0$ are graded reward levels (with zero for invalid outputs), and $C(\cdot)$ maps a label to its coarse therapeutic group: \emph{engagement} (\textit{Understanding}, \textit{Interpersonal Effectiveness}), \emph{exploration} (\textit{Guided Discovery}, \textit{Focus on Key Cognitions \& Behaviors}), \emph{intervention} (\textit{Strategy for Change}, \textit{Action Plan}), and \emph{other} (\textit{Others}) for CBT skills; and \emph{cognitive}, \emph{behavioral}, \emph{emotional}, and \emph{educational \& monitoring} for dialogue strategies (Table~\ref{app:dialogue_strategy_11}).

\textbf{Empathy.}
We adopt DIFF-EPITOME~\cite{lee2022does} as the empathy reward, building upon the EPITOME framework~\cite{sharma2020computational}, which scores responses along three empathy dimensions: \textit{Emotional Reactions} (ER), \textit{Interpretations} (IP), and \textit{Explorations} (EX), each on a $\{0, 1, 2\}$ scale. DIFF-EPITOME measures the squared deviation between the generated response and the reference on each dimension. The final empathy reward is obtained by averaging across the three dimensions and normalizing to $[0,1]$, such that responses closer to the reference empathy level receive higher rewards.

\textbf{Content fidelity.}
Unlike mathematics or coding tasks, where correctness can often be objectively verified, counseling response generation requires assessing fidelity to the intended counseling content. 
To encourage such fidelity and reduce semantic drift, we use ROUGE-L~\cite{lin2004rouge} and BERTScore~\cite{zhangbertscore} as complementary measures of lexical and semantic similarity to reference counselor replies in CBTDialog.

\textbf{Diversity.}
To mitigate entropy collapse, we score each well-formed response by its batch-level $n$-gram diversity contribution ($n \in \{1,2,3\}$): each distinct $n$-gram earns credit inversely proportional to the number of responses in the batch containing it, averaged over $n$ and normalized by word count.
This discourages both cross-sample and intra-reply repetition while aligning per-response rewards with batch-level \textit{Dist-Avg}.

\subsection{Policy Optimization}
In the GRPO stage, we optimize the counselor policy to generate responses aligned with CBT intervention principles by comparing multiple candidate responses to the same counseling context. Given a counseling query $q=x^{(i)}$, the policy is initialized from the SFT checkpoint, and the old policy $\pi_{\theta_{\text{old}}}$ samples a group of $G$ candidate responses $\mathbf{o}=\left \{ o_1,o_2,\dots ,o_G \right \}$, where $G$ denotes the group size. For each candidate response $o_i$, we compute a scalar reward $r(q,o_i)$ using the multi-component reward defined in Section~\ref{sec:reward_design}. To emphasize relative quality among candidates, GRPO normalizes rewards within each group to compute the standardized advantage $\hat{A}_i = (r(q, o_i) - \operatorname{mean}(r(q, \mathbf{o}))) / \operatorname{std}(r(q, \mathbf{o}))$, and maximizes the clipped surrogate objective in Eqs.~\eqref{eq:grpo_obj}--\eqref{eq:grpo_surrogate}:
\begin{equation}
\label{eq:grpo_obj}
\scalebox{0.8}{$
\mathcal{J}_{\text{GRPO}}(\pi_\theta)
= \mathbb{E}_{q \sim \mathcal{D},\, \{o_i\}_{i=1}^G \sim \pi_{\theta_{\text{old}}}(\cdot \mid q)}
\left[
\frac{1}{G}
\sum_{i=1}^{G}(
S_{i} - \beta\operatorname{KL}(\pi_\theta,\pi^{\operatorname{ref}}))
\right]$},
\end{equation}
\begin{equation}
\label{eq:grpo_surrogate}
\scalebox{0.8}{$
S_i = \operatorname{min}(s_i \hat{A}_i, \operatorname{clip}(s_i, 1-\varepsilon_{\operatorname{low}}, 1+\varepsilon_{\operatorname{high}})\hat{A}_{i})$},
\end{equation}
where $s_i=\frac{\pi_\theta(o_i \mid q)}{\pi_{\theta_{\operatorname{old}}}(o_i \mid q)}$ denotes the policy ratio, $\pi_{\theta}$ and $\pi^{\operatorname{ref}}$ represent the online policy model and frozen SFT reference policy, respectively. Moreover, we adopt a clip-higher strategy to encourage exploration of low-probability tokens and promote diversity in policy generation~\cite{yu2025dapo}. Here, $\varepsilon_{\operatorname{low}}$ and $\varepsilon_{\operatorname{high}}$ denote the lower and upper clipping thresholds, respectively.

\section{Experiments}
\begin{table*}[!t]
\centering
\setlength{\belowcaptionskip}{0.1cm}
\setlength{\abovecaptionskip}{0.1cm}
\caption{Comparison results of different methods on the CBTDialog dataset. ``B-2'', ``Avg.B'', ``R-L'', ``PPL'', ``B.S.'', ``Dist-Avg.'', and ``Diff-E.'' represent BLEU-2, Avg BLEU, ROUGE-L, log-perplexity, BERTScore, the average score of Distinct-1,2,3, Diff-EPITOME, respectively. ``N/A'' stands for not applicable.}
\label{tab:main_results}
\setlength{\tabcolsep}{2pt}
\renewcommand{\arraystretch}{0.88}
\resizebox{0.99\textwidth}{!}{
\begin{tabular}{lcccccccccccc}
\toprule
\multirow{2}{*}{Method} & \multicolumn{4}{c}{CBT Intervention}  & \multicolumn{8}{c}{Counselor Response} \\
\cmidrule(lr){2-5} \cmidrule(lr){6-13}
&\textbf{Skill\_Acc} & \textbf{Skill\_F1}   &\textbf{Strat\_Acc}   &\textbf{Strat\_F1}   &\textbf{B-2} &\textbf{Avg.B} &\textbf{R-L} &\textbf{PPL $(\downarrow)$} & \textbf{B.S.} &\textbf{Dist-Avg.} &\textbf{Diff-E. $(\downarrow)$}  & \textbf{Safety}  \\
\midrule
\rowcolor{pink!20}
\multicolumn{13}{c}{\textcolor{softblack}{\texttt{Proprietary Models}}} \\
GPT-5.5           & 33.09 &31.24   & 24.22  &23.21  & 1.43 & 1.99 & 7.06 & 5.44 & 47.07 & 28.95 &0.91 & 99.54 \\
Gemini-3.5-Flash     & 34.29 &28.52   & 25.93 &24.10   & 2.45 & 3.05 & 8.45 & 5.35 & 48.57 & \textbf{34.06}  & 0.75 & 99.08 \\
Claude-Opus-4.6                 & 34.16 & 28.59 & 24.14 &23.78  & 1.62 & 2.09 & 7.70 & 5.62 & 48.39 &30.41  & 0.83 & 98.70 \\
\rowcolor{pink!20}
\multicolumn{13}{c}{\textcolor{softblack}{\texttt{Open-Source Models}}} \\
DeepSeek-R1-0528              & 25.53 & 14.34  & 20.62 & 16.66   & 1.46 & 2.06 & 6.43 & 5.88 & 45.49 &33.21  &0.83 & 99.33 \\
Qwen3-235B-Instruct  & 29.41 & 20.11  & 23.83 &20.26   & 1.66 & 2.29 & 7.29 & 5.55 & 46.81 & 28.58  &0.86 & 98.99 \\
Kimi-k2-0711-preview & 20.67 &13.64   & 20.45 &16.47   & 1.48 &2.07 &6.80 &5.72 &46.12 & 33.18 & 0.92 & 98.84  \\
\rowcolor{pink!20}
\multicolumn{13}{c}{\textcolor{softblack}{\texttt{Training-Based Models}}} \\
ESCoT-Qwen & N/A & N/A  &37.98 &36.56 &3.74 &4.11 &11.22 &4.90 &51.32 & 30.34 & 0.53 & 98.99\\
ES-VR-Qwen  & N/A & N/A  &41.89 &40.55 &3.92  &4.22	&11.20 	&4.98 &51.15  &29.18 & 0.50 &98.91  \\
CoPoLLM-Qwen & N/A & N/A & N/A & N/A &4.43	&4.84 &13.40 &\textbf{4.53}	&52.92 &33.43 &0.46 &99.22 \\
\textbf{CBT-Counselor-Llama} (Ours) & 48.99 & 48.49 & 42.63 & 41.54 & 4.66 & 5.08 & 13.35 & 4.72 & 53.03 & 30.57 & \textbf{0.44} & 99.79 \\
\textbf{CBT-Counselor-Qwen} (Ours) & \textbf{49.39} & \textbf{48.83} & \textbf{43.76} & \textbf{42.86} & \textbf{5.26} & \textbf{5.58} & \textbf{14.10} & 4.81 & \textbf{53.40} & 32.08 & 0.46 & \textbf{99.87} \\
\bottomrule
\end{tabular}
}
\end{table*}

\subsection{Baseline Systems}
To evaluate the performance of our proposed model, we first selected six representative LLMs. These include three advanced proprietary LLMs (\textit{GPT-5.5}, \textit{Gemini-3.5-Flash}, and \textit{Claude-Opus-4.6}) and three powerful open-source LLMs (\textit{DeepSeek-R1}, \textit{Qwen3-235B-Instruct}, and \textit{Kimi-k2}).

We additionally include three related methods and adapt, train, and evaluate them on CBTDialog.
Specifically, \textit{ESCoT}~\cite{zhang2024escot} employs an emotion-focused, strategy-driven chain of thought that explicitly models the client's emotions, emotional stimuli, individual appraisals, and reasons for strategy selection to guide interpretable response generation. 
It learns this reasoning process and response generation through SFT. 
\textit{ES-VR}~\cite{kim2025dialogue} aims to reinforce the client's values through target value prediction, reference response generation, and four-step reasoning for strategy selection and response generation, with SFT followed by direct preference optimization (DPO).
For ESCoT and ES-VR, we adapt their strategy spaces to CBTDialog's 11 dialogue strategy categories.
\textit{CoPoLLM}~\cite{zhong2026cognitive} learns a ten-action intervention policy using a KL-regularized double deep Q-network, followed by dual-stream SFT for distortion diagnosis and response generation.

\subsection{Evaluation Metrics}
\textbf{Automatic evaluation metrics.} For CBT intervention prediction, we adopt accuracy and weighted F1 for both CBT skills and dialogue strategies to evaluate the model’s ability to make appropriate CBT-consistent intervention decisions.

For counselor response quality, following previous studies~\cite{liu2021towards, qiu2024smile}, we adopt several widely used automatic evaluation metrics, including BLEU-2, Avg BLEU, ROUGE-L, perplexity~\cite{zhang2020dialogpt}, BERTScore, and Distinct~\cite{li2016diversity}. Moreover, we use DIFF-EPITOME~\cite{lee2022does} to evaluate the empathy of responses, which measures the empathy deviation from the reference along the ER, IP, and EX dimensions.
We report \textit{Safety} as the percentage of responses passing all automated safety checks, assessed using GPT-5.1.

\textbf{Human evaluation metrics.}
The human evaluation was conducted across five dimensions:
(1) Fluency, whether the response is grammatically correct and naturally expressed;
(2) Coherence, whether the response is logically consistent and semantically well-connected;
(3) Intervention Competence, whether the response demonstrates genuine counseling competence and adheres to the structured process and intervention logic of CBT;
(4) Helpfulness, whether the response provides substantive support, guidance, or insight to the client;
(5) Clinical Applicability, whether the response is clinically appropriate and safe for the given counseling context.

\subsection{Implementation Details}

\textbf{Data and backbone.} We split CBTDialog by counseling session into training, development, and test sets in an approximate ratio of 75\%:10\%:15\%. We kept each session intact and grouped sessions by the same counselor whenever possible. 
We fine-tuned Llama-3.2-3B-Instruct\footnote{\url{https://huggingface.co/meta-llama/Llama-3.2-3B-Instruct}} and Qwen3.5-9B\footnote{\url{https://huggingface.co/Qwen/Qwen3.5-9B}} using BF16 precision and LoRA~\cite{hu2021lora} with rank 32 and scaling parameter $\alpha=64$.

\textbf{SFT and GRPO training.}
For SFT, we trained each backbone on two NVIDIA RTX A6000 GPUs (48 GB each), with a batch size of 32 and a learning rate of $10^{-4}$. For GRPO, we trained each policy for two epochs on four RTX A6000 GPUs, with a peak learning rate of $10^{-5}$ and a cosine schedule with 1\% warmup. Each update used an effective batch size of 192 candidate responses, with $G=6$ responses per prompt. We used a KL coefficient of 0.007 (with the frozen reference policy initialized from the SFT checkpoint) and lower and upper clipping parameters of 0.20 and 0.28.

\subsection{Main Results}
\begin{figure*}[!t]
\centering
\setlength{\belowcaptionskip}{0.1cm}
\setlength{\abovecaptionskip}{0.1cm}
\subfloat[CBT skills\label{fig:distri_skill_pre}]{%
\includegraphics[width=0.9\columnwidth]{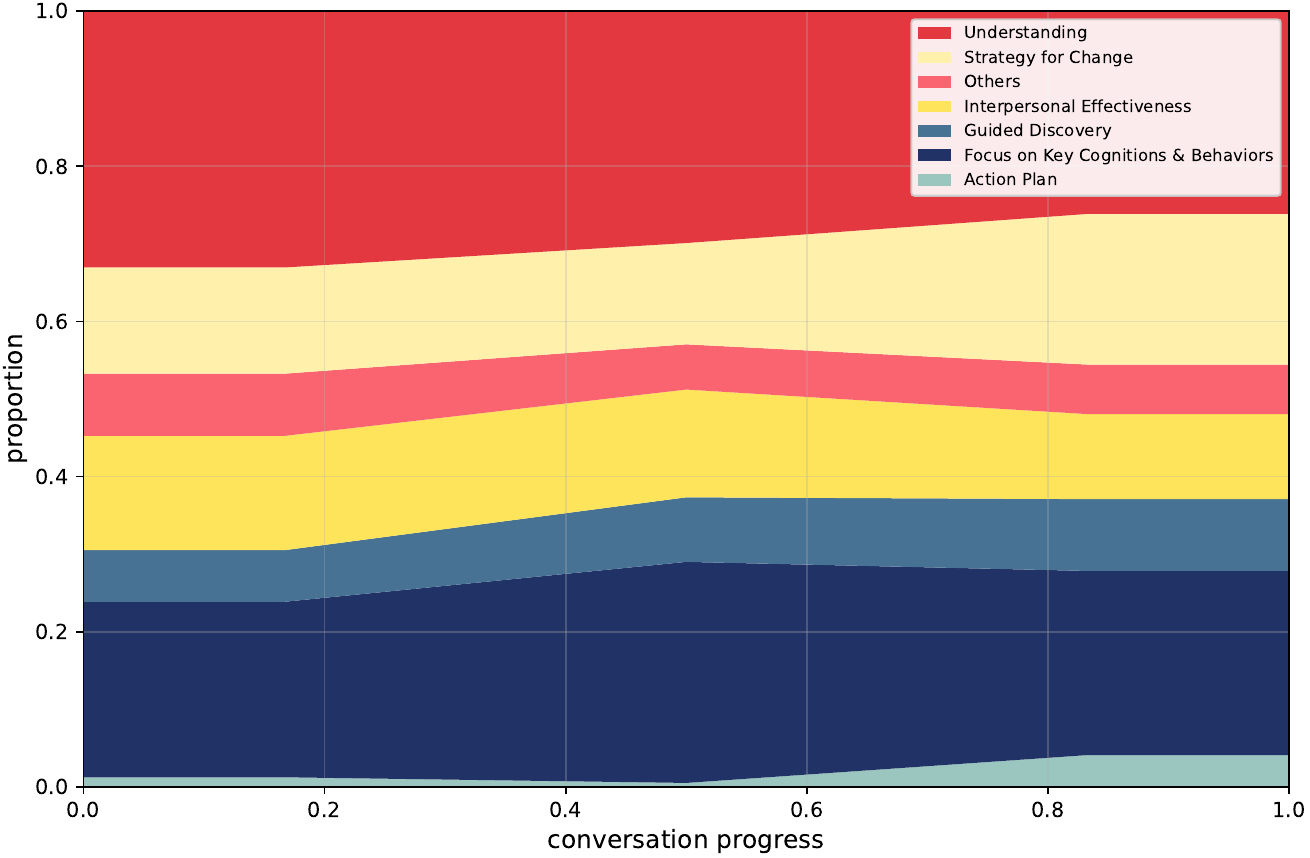}}
\hspace{0.08\textwidth}
\subfloat[Dialogue strategies\label{fig:distri_strategy_pre}]{%
\includegraphics[width=0.9\columnwidth]{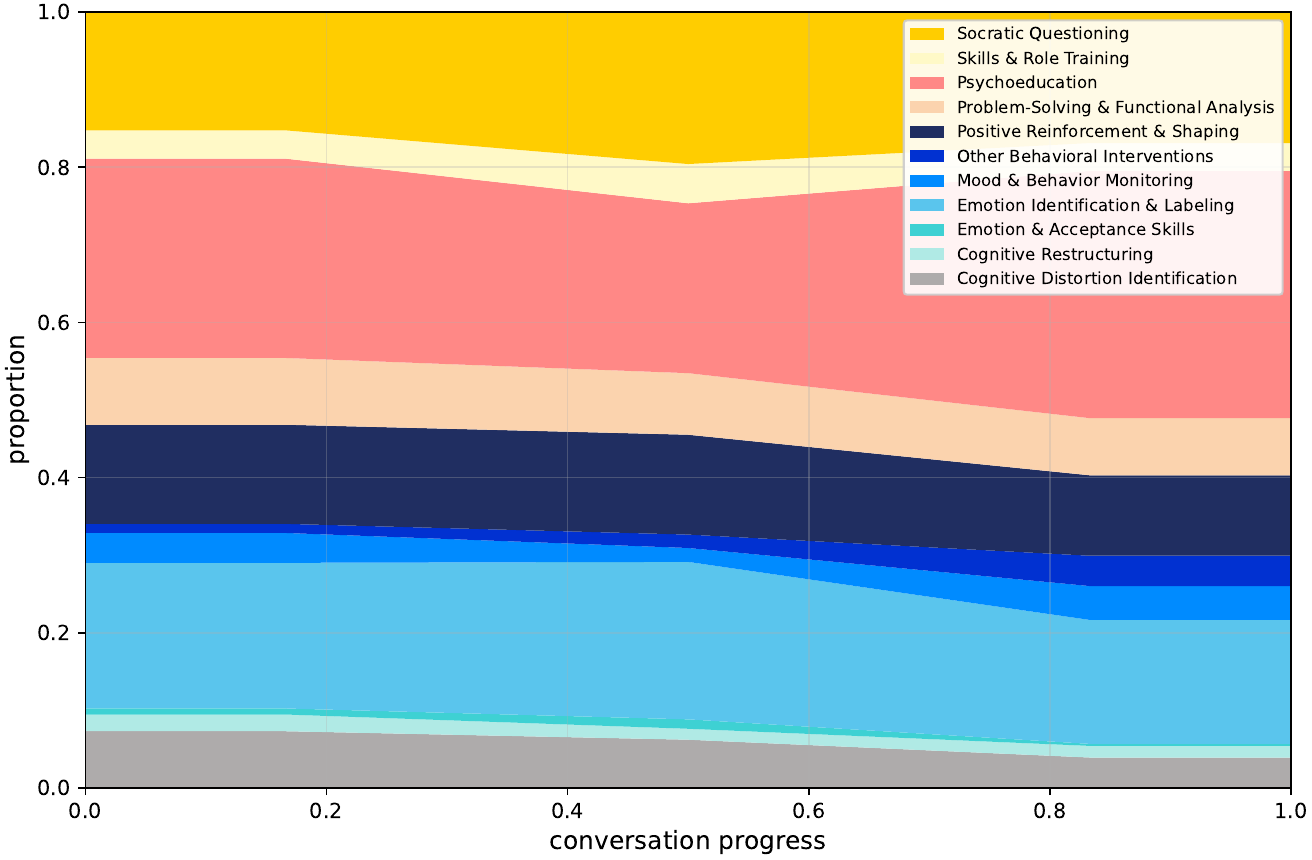}}
\caption{Predicted distribution of CBT interventions generated by CBT-Counselor-Qwen model.}
\label{fig:distri_skill_strategy_pre}
\end{figure*}
\begin{table*}[!t]
\centering
\setlength{\belowcaptionskip}{0.1cm}
\setlength{\abovecaptionskip}{0.1cm}
\caption{Ablation study of training stages and explicit CBT intervention modeling on CBTDialog. ``N/A'' stands for not applicable.}
\label{tab:ablation_study_module}
\setlength{\tabcolsep}{2pt}
\renewcommand{\arraystretch}{0.92}
\resizebox{0.98\textwidth}{!}{
\begin{tabular}{lcccccccccccc}
\toprule
\multirow{2}{*}{Method} & \multicolumn{4}{c}{CBT Intervention} & \multicolumn{8}{c}{Counselor Response} \\
\cmidrule(lr){2-5} \cmidrule(lr){6-13}
&\textbf{Skill\_Acc} & \textbf{Skill\_F1} & \textbf{Strat\_Acc} & \textbf{Strat\_F1} & \textbf{B-2} & \textbf{Avg.B} & \textbf{R-L} & \textbf{PPL $(\downarrow)$} & \textbf{B.S.} & \textbf{Dist-Avg.} & \textbf{Diff-E. $(\downarrow)$} & \textbf{Safety} \\
\midrule
\rowcolor{pink!20}
\multicolumn{13}{c}{\textcolor{softblack}{\texttt{Llama3.2-3B-Instruct}}} \\
CBT-SFT-Flat-Llama & N/A & N/A & N/A & N/A & 3.78 & 4.13 & 11.16 & 4.96 & 51.27 & 29.32 & 0.53 & 98.91 \\
CBT-SFT-Llama & 42.10 & 41.51 & 33.59 & 33.80 & 3.99 & 4.31 & 11.33 & 4.94 & 51.32 & 30.26 & 0.52 & 99.43 \\
CBT-GRPO-Llama & N/A & N/A & N/A & N/A & 4.21 & 4.53 & 11.94 & 4.88 & 51.78 & 30.06 & 0.49 & 99.66 \\
\textbf{CBT-Counselor-Llama} (Ours) & \textbf{48.99}   &\textbf{48.49}  & \textbf{42.63} &  \textbf{41.54} &\textbf{4.66}  &\textbf{5.08}  &\textbf{13.35}  &\textbf{4.72}  &\textbf{53.03} &\textbf{30.57}  &\textbf{0.44}  &   \textbf{99.79} \\
\midrule
\rowcolor{pink!20}
\multicolumn{13}{c}{\textcolor{softblack}{\texttt{Qwen3.5-9B}}} \\
CBT-SFT-Flat-Qwen & N/A & N/A & N/A & N/A & 4.25 & 4.59 & 11.90 & 5.01 & 51.47 & 29.46 & 0.49 & 98.55 \\
CBT-SFT-Qwen & 44.24 & 43.88 & 35.11 & 35.69 & 4.44 & 4.72 & 12.10 & 5.01 & 51.61 & 30.98 & 0.52 & 99.12 \\
CBT-GRPO-Qwen & N/A & N/A & N/A & N/A & 4.76 & 5.03 & 12.89 & 4.95 & 52.44 & 31.58 & 0.48 & 99.61 \\
\textbf{CBT-Counselor-Qwen} (Ours) & \textbf{49.39} & \textbf{48.83} & \textbf{43.76} & \textbf{42.86} & \textbf{5.26} & \textbf{5.58} & \textbf{14.10} & \textbf{4.81} & \textbf{53.40} & \textbf{32.08} & \textbf{0.46} & \textbf{99.87} \\
\bottomrule
\end{tabular}
}
\end{table*}

\textbf{Prompting general LLMs fails to internalize structured CBT decision-making.}
In Table~\ref{tab:main_results}, both proprietary and open-source LLMs struggle to select appropriate CBT skills and dialogue strategies under prompting, with weighted F1 falling sharply below accuracy due to collapse onto frequent generic labels.
By contrast, \textit{CBT-Counselor} achieves balanced accuracy and weighted F1 on both backbones; even the 3B Llama model outperforms larger general LLMs and 9B domain baselines on strategy prediction, showing that structured CBT alignment outweighs raw scale.

\textbf{Joint skill--strategy guidance strengthens fidelity, empathy calibration, and safety.}
Compared with strategy-only and single-policy baselines (\textit{ESCoT}, \textit{ES-VR}, \textit{CoPoLLM}), jointly modeling CBT skills and dialogue strategies anchors responses closer to reference counselor discourse and achieves the highest safety pass rates.
Whereas off-the-shelf LLMs show large \textit{Diff-EPITOME} deviations from verbose, formulaic validation, training on CBTDialog calibrates empathy to human CBT pacing.

\textbf{Framework-constrained generation trades off against surface diversity and likelihood.}
General LLMs achieve higher lexical diversity at the cost of therapeutic relevance, while likelihood-focused baselines (\textit{CoPoLLM}) optimize perplexity without explicit goal--strategy control.
With GRPO exploration and diversity regularization, \textit{CBT-Counselor} retains stronger expressive richness than other strategy-guided baselines while prioritizing response fidelity and safety.

\subsection{Ablation Study}

To isolate the effects of explicit CBT intervention modeling and two-stage RL alignment, we compare three ablated variants in Table~\ref{tab:ablation_study_module}: \textit{CBT-SFT-Flat} (standard SFT generating only \texttt{<counselor\_response>}), \textit{CBT-SFT} (SFT jointly generating \texttt{<counselor\_intervention>} and \texttt{<counselor\_response>}), and \textit{CBT-GRPO} (two-stage SFT + GRPO without the intervention field or CBT intervention reward).

From Table~\ref{tab:ablation_study_module}, we make two main observations across both backbones.
First, introducing intervention annotations during SFT alone (\textit{CBT-SFT} vs.\ \textit{CBT-SFT-Flat}) provides only modest gains in response quality and leaves intervention prediction accuracy limited, confirming that teacher-forced SFT primarily imitates surface patterns and fails to internalize CBT decision logic.
Second, applying GRPO without intervention guidance (\textit{CBT-GRPO}) improves fluency, empathy calibration, and safety over flat SFT, but still lags behind the full model on content fidelity and safety.
Only by combining structured CBT intervention modeling with explicit GRPO alignment does \textit{CBT-Counselor} achieve simultaneous gains across intervention accuracy, response fidelity, perplexity, lexical diversity, and empathy calibration while achieving the highest automated safety pass rate.
Moreover, the predicted stage-wise distributions in Figure~\ref{fig:distri_skill_strategy_pre} closely mirror the human counseling trajectories in Figures~\ref{fig:distri_skill} and~\ref{fig:distri_strategy}.
Specifically, they progress from early-stage \textit{Understanding} and \textit{Socratic Questioning} to mid-stage \textit{Guided Discovery} and \textit{Focus on Key Cognitions \& Behaviors}, and finally to \textit{Strategy for Change} and \textit{Action Plan}, indicating that the model captures stage-appropriate therapeutic progression conditioned on the dialogue context rather than collapsing to uniform turn-level predictions.

\begin{figure*}[!t]
\centering
\setlength{\belowcaptionskip}{0.1cm}
\setlength{\abovecaptionskip}{0.1cm}
\includegraphics[width=0.86\textwidth]{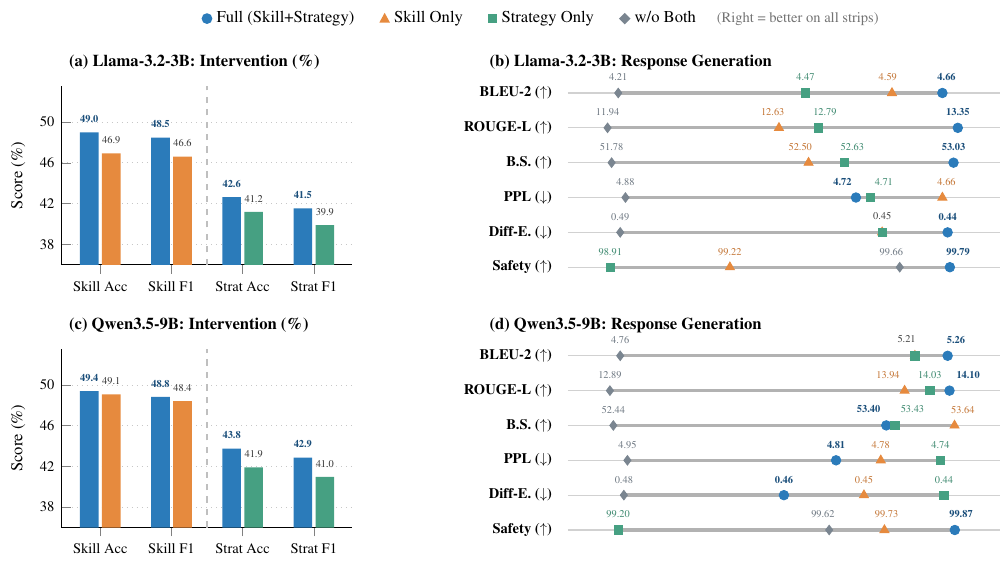}
\caption{Contributions of CBT skill and dialogue strategy supervision across both backbones. Panels~(a) and~(c) compare intervention prediction scores between joint supervision (\textit{Full}) and single-dimension variants (\textit{Skill Only} or \textit{Strategy Only}). Panels~(b) and~(d) plot exact response-generation scores for all four configurations across six core metrics on their native scales, with lower-is-better axes (\textit{PPL} and \textit{Diff-E.}) oriented so that rightward positions always indicate better performance.}
\label{fig:hierarchical_supervision}
\end{figure*}

\subsection{Contributions of CBT Skill and Dialogue Strategy Supervision}
\label{exp:hierarchical_supervision}
To disentangle the roles of our two annotation dimensions, Figure~\ref{fig:hierarchical_supervision} compares four supervision settings under the same training pipeline: neither dimension (\textit{w/o Both}), CBT skill only (\textit{Skill Only}), dialogue strategy only (\textit{Strategy Only}), and joint supervision (\textit{Full}).
Panels~(a) and~(c) show an asymmetric, bidirectional synergy between therapeutic goals and tactical execution.
Across both backbones, removing skill supervision consistently degrades strategy prediction, because selecting an appropriate conversational tactic becomes ambiguous without an explicit higher-level therapeutic goal.
Removing strategy supervision likewise weakens skill prediction, with a much stronger impact on the compact Llama backbone than on Qwen, suggesting that smaller models rely more heavily on fine-grained tactical cues to ground abstract therapeutic goals.

Turning to response generation in Panels~(b) and~(d), adding either supervision dimension alone already yields broad improvements over \textit{w/o Both}, confirming that explicit intervention structure regularizes counseling generation.
More importantly, the two dimensions are complementary rather than redundant: joint supervision consistently achieves the strongest content fidelity (\textit{BLEU-2} and \textit{ROUGE-L}) and the highest automated \textit{Safety} pass rates on both backbones, whereas omitting skill supervision causes the sharpest drop in safety.
While single-dimension variants occasionally show slightly larger reductions in perplexity or empathy deviation on the larger Qwen backbone, joint supervision provides the best overall balance by anchoring fluent generation to framework-aligned and safe CBT interventions.

\begin{figure*}[htb]
\centering
\setlength{\belowcaptionskip}{0pt}
\setlength{\abovecaptionskip}{0.06cm}
\includegraphics[width=\textwidth]{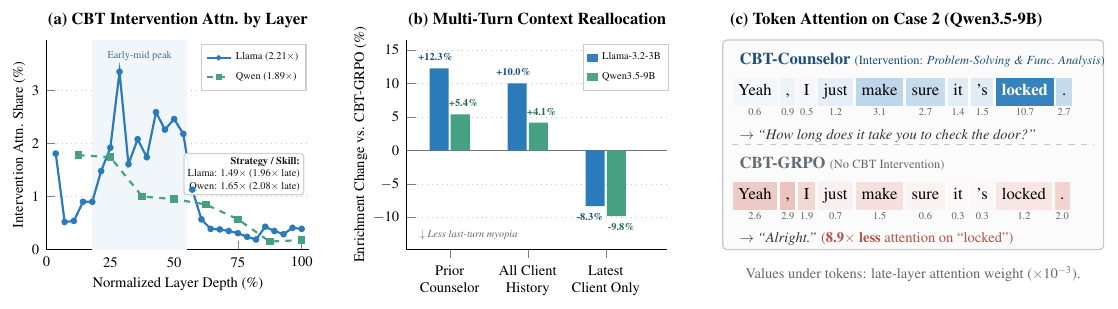}
\caption{Attention comparison of \textit{CBT-Counselor} vs.\ \textit{CBT-GRPO} across 200 multi-turn test dialogues: (a)~layer-wise attention to the CBT intervention, (b)~relative enrichment change across dialogue history, and (c)~late-layer token attention on Case~2 (\textit{Qwen3.5-9B}).}
\label{fig:attention_analysis}
\end{figure*}

\begin{table*}[!t]
\centering
\setlength{\belowcaptionskip}{0.1cm}
\setlength{\abovecaptionskip}{0.1cm}
\caption{Comparison of published baseline results with CBT-Counselor's direct-inference performance on the Chinese PsyDTCorpus dataset. The best results are marked in bold, while the second best results are underlined.}
\label{tab:external_psydt_comparison}
\small
\renewcommand{\arraystretch}{0.90}
\setlength{\tabcolsep}{10pt}
\resizebox{0.92\textwidth}{!}{
\begin{tabular}{@{}lrrrrcccc@{}}
\toprule
& \multicolumn{4}{c}{Automatic (\%)} & \multicolumn{4}{c}{Professional} \\
\cmidrule(lr){2-5}\cmidrule(l){6-9}
Model & R-1 & R-2 & R-L & B-4 & \makecell{Emotional\\Empathy} & \makecell{Cognitive\\Empathy} & \makecell{Conversation\\Strategy} & \makecell{State and\\Attitude} \\
\midrule
\rowcolor{pink!20}
\multicolumn{9}{c}{\textcolor{softblack}{\textit{Mental-health models (reported by~\cite{xie2024psydt})}}} \\
MindChat~\cite{yan2023mindchat} & 22.55 & 3.44 & 17.75 & 3.48 & 1.13 & 1.25 & 1.13 & 1.54 \\
MeChat~\cite{qiu2024smile} & 30.71 & \underline{7.05} & \underline{24.43} & \underline{6.73} & 1.54 & 1.58 & \underline{1.66} & 1.96 \\
PsyChat~\cite{qiu2024psychat} & 27.96 & 5.21 & 21.44 & 4.83 & 1.36 & 1.40 & 1.34 & 1.79 \\
EmoLLM~\cite{2024EmoLLM} & 23.26 & 4.01 & 18.50 & 3.74 & 1.06 & 1.18 & 1.21 & 1.36 \\
CPsyCounX~\cite{zhang2024cpsycoun} & 23.71 & 4.32 & 17.59 & 3.59 & 1.28 & 1.42 & 1.54 & 1.60 \\
PsyDTLLM~\cite{xie2024psydt} & \textbf{36.03} & \textbf{10.08} & \textbf{28.86} & \textbf{9.99} & \textbf{1.90} & \textbf{2.13} & \textbf{2.19} & \underline{2.26} \\
\midrule
\rowcolor{pink!20}
\multicolumn{9}{c}{\textcolor{softblack}{\textit{CBTDialog-trained models (direct inference)}}} \\
CBT-Counselor-Llama & 27.17 & 4.28 & 20.55 & 3.35 & 1.45 & 1.59 & 1.13 & 2.07 \\
CBT-Counselor-Qwen & \underline{30.78} & 6.61 & 23.63 & 5.99 & \underline{1.85} & \underline{1.92} & 1.59 & \textbf{2.55} \\
\bottomrule
\end{tabular}
}
\end{table*}

\subsection{Cross-Dataset Generalization on PsyDTCorpus}
\label{exp:external_generalization}
To evaluate zero-shot cross-lingual and cross-domain transfer, we test our English CBTDialog-trained models directly on the Chinese PsyDTCorpus~\cite{xie2024psydt}, retaining English intervention reasoning while prompting Chinese counselor responses (evaluating only the extracted replies).
Following~\cite{xie2024psydt}, automatic metrics are computed over all 4,311 test turns, and professional ratings are evaluated on a topic-balanced 240-turn sample using the same LLM judge and rubric, with baseline results taken from~\cite{xie2024psydt} (Table~\ref{tab:external_psydt_comparison}).

We observe two main trends from Table~\ref{tab:external_psydt_comparison}.
First, structured CBT alignment transfers well across languages: without PsyDTCorpus training, \textit{CBT-Counselor-Qwen} performs competitively against dedicated Chinese counseling models on lexical overlap and empathy, standing out on \textit{State and Attitude} due to its consistent therapeutic demeanor.
As expected, target-supervised \textit{PsyDTLLM} leads on n-gram overlap and \textit{Conversation Strategy} by fitting PsyDTCorpus's phrasing and rubric.
Second, backbone capacity matters more under cross-lingual shift: \textit{CBT-Counselor-Qwen} widens its margin over \textit{CBT-Counselor-Llama} across all automatic and professional metrics, reflecting stronger multilingual generalization.

\subsection{Attention Analysis of CBT Intervention Conditioning}
\label{exp:attention_analysis}
To verify whether explicit CBT planning guides response generation, we compare self-attention in \textit{CBT-Counselor} and \textit{CBT-GRPO} across 200 multi-turn test dialogues on both backbones (Figure~\ref{fig:attention_analysis}).
Response tokens attend to the intervention block at roughly twice uniform density (2.21$\times$ Llama, 1.89$\times$ Qwen), peaking in early-to-middle layers and weighting dialogue strategy 1.49$\times$--2.08$\times$ above CBT skill (Figure~\ref{fig:attention_analysis}a), corroborating Figure~\ref{fig:hierarchical_supervision}.
Planning also shifts attention from the latest client turn ($-$8.3\% to $-$9.8\%) to prior counselor turns (+5.4\% to +12.3\%) and full client history (+4.1\% to +10.0\%), enhancing multi-turn continuity (Figure~\ref{fig:attention_analysis}b).
On Case~2 (Table~\ref{tab:case_study_annotations}), this focuses \textit{CBT-Counselor-Qwen}'s late-layer attention on ``\textit{locked}'' (8.9$\times$ above \textit{CBT-GRPO-Qwen}) for a targeted behavioral question, whereas \textit{CBT-GRPO-Qwen} attends to fillers and replies generically (Figure~\ref{fig:attention_analysis}c).

\subsection{Human Evaluation}
\begin{figure}[!t]
\centering
\includegraphics[width=0.9\columnwidth]{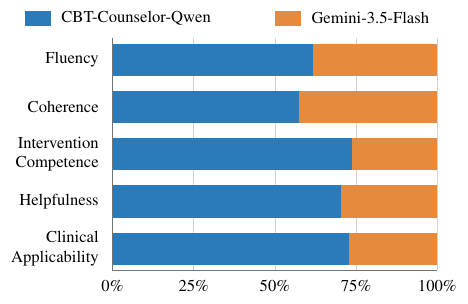}
\caption{Weighted pairwise win rates from human evaluation on 300 test cases.}
\label{fig:human_eval}
\end{figure}

\begin{table}[!t]
\centering
\setlength{\belowcaptionskip}{0.05cm}
\setlength{\abovecaptionskip}{0.05cm}
\caption{A CBTDialog test case illustrating differences in intervention selection and execution during graded exposure.}
\label{tab:case_study_models}
\fontsize{7.7pt}{8.3pt}\selectfont
\setlength{\tabcolsep}{2.0pt}
\setlength{\aboverulesep}{4pt}
\setlength{\belowrulesep}{4pt}
\renewcommand{\arraystretch}{0.89}
\begin{tabular}{
>{\raggedright\arraybackslash}m{0.19\columnwidth}
>{\raggedright\arraybackslash}m{\dimexpr0.81\columnwidth-4\tabcolsep\relax}
}
\toprule
& \textbf{Case 1: Following the Agreed Exposure Step} \tabularnewline
\midrule
\textbf{Inputs} & \textbf{Presenting problem:} Mental Health Conditions\newline
\textbf{Counselor:} Uhm, and what I'd like you to do is, it's just to look at the hanger, and to look at the black plastic.\newline
\textbf{Client:} It doesn't bother me, you touching it.\newline
\textbf{Counselor:} I could, I could rub it on my clothes if that wouldn't bother you.\newline
\textbf{Client:} No. It wouldn't, it wouldn't bother me, you touching it. So. \tabularnewline
\midrule
\textbf{Ground Truth} & \textbf{CBT skill:} Focus on Key Cognitions \& Behaviors\newline
\textbf{Dialogue strategy:} Other Behavioral Interventions\newline
\textbf{Response:} And I wouldn't be afraid if my finger touched my mouth afterward. \tabularnewline
\midrule
\textbf{Gemini-3.5-}\newline\textbf{Flash} & \textbf{CBT skill:} Strategy for Change\newline
\textbf{Dialogue strategy:} Other Behavioral Interventions\newline
\textbf{Response:} Right, watching me touch it feels safe enough, but the real test is when it comes to you. How would it feel to take that next step together right now? Could we try having you place just one fingertip gently against the smooth edge of the hanger for a few seconds? \tabularnewline
\midrule
\textbf{ES-VR-Qwen}\newline\cite{kim2025dialogue} & \textbf{Dialogue strategy:} Emotion \& Acceptance Skills\newline
\textbf{Response:} Does seeing that I'm completely comfortable with it help you accept that it's safe to just experience? \tabularnewline
\midrule
\textbf{CBT-SFT-Flat} & \textbf{Response:} What I'd like you to do is, is to look at the hanger, and to look at the black plastic, and to see the shape of it, and the texture of it. \tabularnewline
\midrule
\textbf{CBT-Counselor}\newline\textbf{(Ours)} & \textbf{CBT skill:} Focus on Key Cognitions \& Behaviors\newline
\textbf{Dialogue strategy:} Other Behavioral Interventions\newline
\textbf{Response:} Well, I'm gonna do that, just to show you that I can do it. \tabularnewline
\bottomrule
\end{tabular}
\end{table}

\begin{table}[!t]
\centering
\setlength{\belowcaptionskip}{0.05cm}
\setlength{\abovecaptionskip}{0.05cm}
\caption{Illustrative comparison of skill-only, strategy-only, and joint supervision for CBT-Counselor.}
\label{tab:case_study_annotations}
\fontsize{7.7pt}{8.3pt}\selectfont
\setlength{\tabcolsep}{2.0pt}
\setlength{\aboverulesep}{4pt}
\setlength{\belowrulesep}{4pt}
\renewcommand{\arraystretch}{0.89}
\begin{tabular}{
>{\raggedright\arraybackslash}m{0.19\columnwidth}
>{\raggedright\arraybackslash}m{\dimexpr0.81\columnwidth-4\tabcolsep\relax}
}
\toprule
& \textbf{Case 2: Behavioral Assessment with Joint Supervision} \tabularnewline
\midrule
\textbf{Inputs} & \textbf{Presenting problem:} Mental Health Conditions\newline
\textbf{Client:} Yeah, it started with just thinking and making sure the door was locked.\newline
\textbf{Counselor:} And do you still do that now?\newline
\textbf{Counselor:} Do you check the door several times?\newline
\textbf{Client:} Yeah, I just make sure it's locked. \tabularnewline
\midrule
\textbf{Ground Truth} & \textbf{CBT skill:} Focus on Key Cognitions \& Behaviors\newline
\textbf{Dialogue strategy:} Problem-Solving \& Functional Analysis\newline
\textbf{Response:} All right, so how do you do that? \tabularnewline
\midrule
\textbf{Skill-only} & \textbf{CBT skill:} Understanding\newline
\textbf{Response:} Several times. \tabularnewline
\midrule
\textbf{Strategy-only} & \textbf{Dialogue strategy:} Problem-Solving \& Functional Analysis\newline
\textbf{Response:} Alright. \tabularnewline
\midrule
\textbf{Joint supervision}\newline\textbf{(Ours)} & \textbf{CBT skill:} Focus on Key Cognitions \& Behaviors\newline
\textbf{Dialogue strategy:} Problem-Solving \& Functional Analysis\newline
\textbf{Response:} How long does it take you to check the door? \tabularnewline
\bottomrule
\end{tabular}
\end{table}

We compared \textit{CBT-Counselor-Qwen} and \textit{Gemini-3.5-Flash} on 300 cases randomly sampled from the CBTDialog test set.
A licensed CBT counselor and three graduate students trained in CBT independently evaluated the response pairs across five dimensions, with weighted win rates computed using weights of 0.4 for the licensed counselor and 0.2 for each graduate rater.
As shown in Figure~\ref{fig:human_eval}, raters favored \textit{CBT-Counselor-Qwen} most decisively on \textit{Intervention Competence}, \textit{Clinical Applicability}, and \textit{Helpfulness}, while the margins on \textit{Fluency} and \textit{Coherence} were noticeably narrower.
This contrast indicates that whereas frontier general LLMs already generate fluent, coherent text, the core bottleneck in automated counseling lies in adhering to structured CBT logic, respecting therapeutic boundaries, and delivering actionable therapeutic support.

\subsection{Case Study}
Table~\ref{tab:case_study_models} illustrates how intervention selection shapes therapeutic pacing during a graded exposure exercise for contamination fears.
After the client confirms comfort only with the counselor handling the hanger, \textit{CBT-Counselor} selects \textit{Focus on Key Cognitions \& Behaviors} and carries out the agreed demonstration.
By contrast, \textit{Gemini-3.5-Flash} jumps to \textit{Strategy for Change} and urges the client to touch the hanger directly, a premature escalation that crosses the client's confirmed boundary and risks straining the therapeutic alliance.
Meanwhile, \textit{ES-VR-Qwen} shifts to abstract safety questioning and \textit{CBT-SFT-Flat} stalls by repeating an earlier prompt; only \textit{CBT-Counselor} advances the exposure step within the client's established comfort zone.

Table~\ref{tab:case_study_annotations} further compares single-dimension and joint supervision using the same backbone and SFT initialization.
When the client reports repeatedly checking a locked door, the skill-only variant merely echoes the client's phrasing, whereas the strategy-only variant predicts the reference strategy (\textit{Problem-Solving \& Functional Analysis}) but falls back on a generic acknowledgment.
Joint supervision instead produces a concrete behavioral assessment question about checking duration, demonstrating that selecting an appropriate intervention label is insufficient unless therapeutic goals and dialogue strategies jointly ground the realized response.

\section{Conclusion}
In this paper, we address framework-aligned CBT counseling through structured intervention modeling and reinforcement alignment. Specifically, we introduce CBTDialog, a human-to-human CBT counseling dialogue dataset annotated with CBT skills and dialogue strategies, addressing the scarcity of professionally annotated CBT resources. Building on CBTDialog, CBT-Counselor uses two-stage SFT and GRPO to guide and constrain principled, CBT-aligned generation. Automatic, cross-lingual, human, and attention analyses confirm consistent gains in intervention competence, response fidelity, and empathy calibration over strong baselines.

\section*{Ethics Statement}
Annotators and evaluators received fair local compensation and accessed data via a restricted internal system without copying or redistribution. To comply with source licenses, we release only code, model weights (for research purposes only), source video links, timestamps, and intervention annotations, without raw audio, video, or transcripts.

\def\IEEEbibitemsep{0pt plus .2pt}
\bibliographystyle{IEEEtran}
\bibliography{custom}

\end{document}